\PassOptionsToPackage{pdftex}{graphicx}
\documentclass[9pt, conference, a4paper, compsocconf]{IEEEtran}
\usepackage{amsmath,amsxtra,amssymb,amsthm,latexsym,amscd,amsfonts}
\usepackage[utf8]{vietnam}
\usepackage[top=2.7cm, bottom = 5.4cm, left=2.72cm, right = 2.85cm]{geometry}
\usepackage{balance}

\usepackage{fancyhdr}
\usepackage{cite}
\usepackage{algorithmic}
\usepackage{graphicx}
\usepackage{textcomp}
\usepackage{booktabs}
\usepackage{tabularx}
\usepackage{xcolor}
\usepackage{amsmath,amsxtra,amssymb,amsthm,latexsym,amscd,amsfonts}
\usepackage{pgfplots}
\usepackage{multirow}
\usepackage{subcaption}
\pgfplotsset{compat=1.17}

\usepackage{tikz}
\usetikzlibrary{positioning}
\usetikzlibrary{arrows.meta}
\usetikzlibrary{shapes}
\usetikzlibrary{calc}
\usetikzlibrary{fit}
\usepackage[english]{babel} 
\usepackage{fancyhdr}
\ifCLASSINFOpdf
\usepackage[pdftex]{graphicx}
  \DeclareGraphicsExtensions{.pdf,.jpeg,.png,.jpg}
\else
\usepackage[dvips]{graphicx}
  \DeclareGraphicsExtensions{.eps}
\fi
\usepackage{array}

\usepackage{caption}
\usepackage[font=footnotesize]{subfig}

\makeatletter
\def\ps@IEEEtitlepagestyle{%
\def\@oddhead{\hfil \small{\textit{Hội thảo khoa học Quốc gia về Trí tuệ nhân tạo 2027 (FJCAI) - Đà Nẵng, 8-9/4/2027}\hfil}%
	\def\@evenhead{\hfil\small{\textit{Hội thảo khoa học Quốc gia về Trí tuệ nhân tạo 2027 (FJCAI) - Đà Nẵng, 8-9/4/2027}\hfil}}%
		\def\@oddfoot{\scriptsize \thepage \hfil }%
		\def\@evenfoot{\scriptsize \hfil \thepage}
	}
}

\def\@maketitle{%
  \newpage
  \null
  \begin{center}%
    {%
      \fontsize{16}{18}\selectfont
      \bfseries \@title \par
    }%
    \vskip 4em%
    {%
    \fontsize{9}{3.5}\selectfont

      \begin{tabular}[t]{c}%
        \@author
      \end{tabular}\par
    }%
  \end{center}%
  \par
}

\renewenvironment{abstract}
  {\normalfont
   \if@twocolumn
     \@IEEEabskeysecsize\bfseries\textit{\abstractname}:
   \else
     \begin{center}\@IEEEabskeysecsize\textbf{\abstractname}\end{center}
     \@IEEEabskeysecsize
     \setlength{\parindent}{0pt}   
     \noindent
   \fi}
  {\par}

\renewenvironment{abstract}
  {\normalfont
   \@IEEEabskeysecsize
   \setlength{\parindent}{0pt}
   \noindent
   \if@twocolumn
     \bfseries\textit{\abstractname}:
   \else
     \begin{center}\textbf{\abstractname}\end{center}
   \fi}
  {\par}

\renewenvironment{IEEEkeywords}
  {\normalfont
   \@IEEEabskeysecsize
   \vspace{0.3em}
   \setlength{\parindent}{0pt}
   \noindent
   {\bfseries\itshape \IEEEkeywordsname: }\ignorespaces}
  {\par}

\makeatother

\makeatletter
\AtBeginDocument{
  \renewcommand{\abstractname}{Abstract}
}
\renewcommand{\IEEEkeywordsname}{Keywords}
\makeatother

\usepackage{url}

\newcommand{\val}[2]{#2}
\newif\ifhumancheck
\humanchecktrue
\ifdefined\nohumancheck \humancheckfalse \fi
\newcommand{\etabar}{\bar{\eta}}
\definecolor{palGreen}{HTML}{15803D}\definecolor{palRed}{HTML}{B91C1C}\definecolor{palBlue}{HTML}{1D4ED8}
\definecolor{palTeal}{HTML}{0E7490}\definecolor{palGrey}{HTML}{6B7280}\definecolor{palGemma}{HTML}{0072B2}
\newcommand{\outpos}[1]{\textcolor{palGreen}{\textbf{#1}}}

\newcommand{\outinc}[1]{\textcolor{palGrey}{#1}}

\newcommand{\yesw}[1]{\textcolor{palGreen}{#1}}
\newcommand{\now}[1]{\textcolor{palRed}{#1}}
\definecolor{palOrange}{HTML}{C2410C}
\newcommand{\kwread}[1]{\textcolor{palBlue}{#1}}
\newcommand{\kwfmt}[1]{\textcolor{palOrange}{#1}}
\definecolor{palRose}{HTML}{BE123C}
\newcommand{\detw}[1]{\textcolor{palRose}{#1}}
\newcommand{\ratw}[1]{\textcolor{palTeal}{#1}}

\begin{document}
\pagenumbering{gobble}
\fontsize{9}{10}
\selectfont

\fancyhead[RE,LO]{\centering{\small{\textit{Hội thảo khoa học Quốc gia về Trí tuệ nhân tạo 2027 (FJCAI) - Đà Nẵng, 8-9/4/2027}}}}

\title{Breaking Ties for Free: Probability Read-Outs of Open Multimodal Judges for Best-of-N Text-to-Image Selection}

\author{\IEEEauthorblockN{Gia-Huy Thai\textsuperscript{1,2}, Van-Truong Le\textsuperscript{1,2}}
	\IEEEauthorblockA{\textsuperscript{1}Faculty of Information Technology, University of Science, Ho Chi Minh City, Vietnam}
	\IEEEauthorblockA{\textsuperscript{2}Vietnam National University, Ho Chi Minh City, Vietnam}
	\IEEEauthorblockA{Email: \{23120008, 23120181\}@student.hcmus.edu.vn}
}

\maketitle

\begin{abstract}
In best-of-N text-to-image generation, a multimodal judge keeps the best of several images by its Yes or No answer or probability of Yes. Probabilities are known to help, but for judges without fine-tuning we found no measure of how much, why, or at what cost. Qwen3-VL-8B and Gemma-3-12B choose among 16 SANA-1.6B images for each of 400 GenEval-style prompts. GenEval's detector grades but never selects. Tests are pre-registered. At no extra call, the probability raises the pick's detector accuracy by a modest \val{H1a Qwen dJ4 points abs}{3.2} and \val{H1a Gemma dJ4 points abs}{4.0} points with four candidates, on a scale from a random pick's \val{random pick accuracy R, percent}{58.4} percent to an oracle pick's \val{oracle O(4), percent}{78.1}. Gemma-3-12B's larger gain reflects its excess Yes answers. On our images, the answer is this probability cut at one half, so several images usually share the top answer. The gain comes from breaking these ties. Per-element questions (\val{x C4 atomic calls per image}{2.44} calls), a tie-breaking score question or another judge add no confirmed gain over the better judge's single call. \ifhumancheck One rater, an author, checked only Qwen3-VL-8B: where its read-outs keep images with opposite detector verdicts, the rater mostly gives both the same verdict, supporting the gain's direction, not its size.\fi{}
\end{abstract}


\IEEEpeerreviewmaketitle

\section{Introduction}
\begin{figure*}[!t]
\centering
\includegraphics[width=\textwidth]{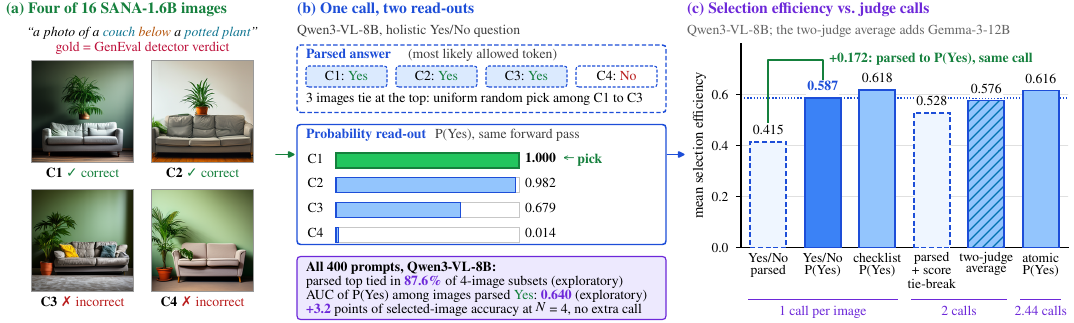}
\caption{Reading $P(\text{Yes})$ breaks the ties of the parsed answer at no extra judge call. (a) Four of the 16 SANA-1.6B images of one prompt with their detector verdict, chosen for illustration\ifhumancheck{} from the pivotal pairs of Section~\ref{sec:gold}\fi. (b) Qwen3-VL-8B, one call per image: the parsed answer ties C1 to C3, so the pick is a uniform draw among them; $P(\text{Yes})$ from the same calls ranks the detector-correct C1 first.\ifhumancheck{} The rater also judged C1 correct and C3 incorrect, but the rater's verdicts favour the probability pick in only \val{S02 pairs human logit better}{10} of the \val{S02 pairs}{50} pivotal pairs, the detector's in \val{S02 pairs detector favours logit}{43} (exploratory).\fi{} (c) Mean selection efficiency $\etabar$ over $N\in\{2,4,8\}$ against judge calls per image for five Qwen3-VL-8B selectors and the two-judge average (hatched). None of the other selectors beats Yes/No $P(\text{Yes})$ (dotted line) after Holm correction (Table~\ref{tab:confirmatory}, Fig.~\ref{fig:tests}). Section~\ref{sec:setup} defines $\etabar$, $\mathrm{Acc}@4$ and the selectors.}
\label{fig:hero}
\end{figure*}
Best-of-$N$ selection is a common way to spend test-time compute in text-to-image generation: sample $N$ images, ask a verifier which one matches the prompt best, and keep it \cite{ma2025inferencescaling,sabour2025fmtt}. Increasingly, this choice is made by a multimodal large language model (MLLM) used as a judge \cite{sabour2025fmtt,xin2025dmllmtts}. Whether extra samples turn into better images therefore depends on the judge, which raises a basic question: how should the judge be read?

Asked whether an image shows its prompt, such a judge can be read in two ways: parse its generated answer (``Yes'' or ``No''), or read the probability $P(\text{Yes})$ it assigns to the answer ``Yes''. The second needs token probabilities, which open models expose. Probability read-outs are established for text judges \cite{liu2023geval,wang2025judgedist}, and VQAScore \cite{lin2024vqascore} shows on image-text matching that the likelihood of ``Yes'' beats checking the generated answer. For best-of-$N$ text-to-image selection, Bucciarelli et al.\ report the same direction with verifiers fine-tuned on GenEval detector labels and one compute budget \cite{bucciarelli2026vhs}. For off-the-shelf judges, four questions remain open: how large the gain is, how it behaves as $N$ grows, where it comes from, and whether costlier changes (one question per prompt element, a second judge) add to it.

These questions matter because the parsed answer leaves much of the selection to chance. In an exploratory count with Qwen3-VL-8B, a random subset of four images of a prompt has a tied top in \val{x C1 qwen3vl_8b subset tied N=4, percent}{87.6}\% of cases, and the parsed pick is then a coin flip among them, though the same call's probability still orders them (Fig.~\ref{fig:hero}). Whether a finer read-out turns these ties into better picks can only be judged against a gold that the judge never sees; a gold from the judge or a similar model could reward agreement with the judge, not correct images.

We vary the read-out, the question format (one holistic question per image or one question per prompt element) and the number of judges, using two open judges from different families, Qwen3-VL-8B \cite{bai2025qwen3vl} and Gemma-3-12B \cite{gemmateam2025gemma3}, on SANA-1.6B images \cite{xie2025sana}. We measure the share of the oracle's gain over a random pick (the headroom) that a judge-based pick recovers, next to the accuracy of the selected image. The gold, the GenEval object detector \cite{ghosh2023geneval}, was fixed before any judge ran and never enters selection (Fig.~\ref{fig:pipeline}), and the tests were pre-registered (Section~\ref{sec:prereg}).\ifhumancheck{} One human rater checks the gold (Section~\ref{sec:gold}).\fi{} Analyses defined after the results are marked exploratory. Our claims are:
\begin{itemize}
\item \emph{Size.} Reading $P(\text{Yes})$ instead of the parsed answer adds \val{H1a Qwen dJ4 points abs}{3.2} points of selected-image accuracy at $N=4$ for Qwen3-VL-8B and \val{H1a Gemma dJ4 points abs}{4.0} for Gemma-3-12B, and the pre-registered test on mean selection efficiency is positive for both judges after Holm correction; the larger Gemma-3-12B value reflects its saturated parsed answers, not better probabilities. The gain is free but modest, and, descriptively, it keeps its share of the headroom as $N$ grows while the parsed answer loses share.
\item \emph{Source.} The gain is tie-breaking: the parsed answer equals $P(\text{Yes})>0.5$ on every image, and among images parsed Yes, $P(\text{Yes})$ ranks a detector-correct image above an incorrect one with probability \val{x C2 qwen3vl_8b auc yes}{0.640} and \val{x C2 gemma3_12b auc yes}{0.643} for the two judges, a modest signal (exploratory).
\item \emph{Cost.} Nothing that costs more judge calls beats the better judge's one-call probability read-out after correction, including one question per prompt element (atomic $P(\text{Yes})$, \val{x C4 atomic calls per image}{2.44} calls per image), a parsed + score tie-break and the two-judge average.
\ifhumancheck
\item \emph{Gold.} A pre-registered check with one human rater (Section~\ref{sec:gold}) agrees with the direction of the gain but gives both images the same verdict in \val{S02 pairs human ties}{39} of the \val{S02 pairs}{50} pivotal pairs, so the detector-measured size for Qwen3-VL-8B is not supported at face value; Gemma-3-12B was not checked.
\fi
\end{itemize}

\section{Related Work}
\subsection{Verifier-Guided Selection in Text-to-Image Generation}
Ma et al.\ search over diffusion noise with verifiers \cite{ma2025inferencescaling}, Sabour et al.\ use the Yes and No logits of an open VLM as the reward of a test-time search \cite{sabour2025fmtt}, and trained reward models such as ImageReward \cite{xu2023imagereward} keep the best of many generations. PARM \cite{zhang2025parm} and dMLLM-TTS \cite{xin2025dmllmtts} select images by the probability of ``yes'' but report no parsed-answer baseline. Seo finds that VLM judges picking one of a few images depend on the order in which the images are shown \cite{seo2026judgeacts}. None of these works compares the parsed answer and $P(\text{Yes})$ of the same judge as selection rules; each fixes one way of reading the judge.

\subsection{Reading MLLM Judges: Parsed Answers vs Probabilities}
G-Eval weights each possible rating by its token probability because language model judges mostly output integers and so produce many ties \cite{liu2023geval}, and Wang et al.\ find that the mean of the judgment-token distribution outperforms its mode in text evaluation \cite{wang2025judgedist}. For images, VQAScore defines text-to-image alignment as the probability of ``Yes'' and, with one model, shows that it beats checking the generated answer on image-text matching \cite{lin2024vqascore} (App.~E, Table~\val{cite vqascore table}{15}). Chen et al.\ find VQAScore-style probabilities better correlated with human ratings than the answers to generated questions for \val{cite chen models}{4 of 5} MLLMs \cite{chen2025mllmt2ieval}. Probabilities are not confidences, though: MLLM judges of text-to-image outputs are overconfident, and prompt ensembles improve their calibration \cite{slyman2025calibrating}, the closest precedent for our two-phrasing control; we use $P(\text{Yes})$ only to order images. In text best-of-$N$, Landesberg finds that pointwise judge scores tie in \val{cite landesberg pairwise ties}{67}\% of within-prompt pairwise comparisons (top-1 ties in \val{cite landesberg top-1 ties}{99}\%) and that best-of-4 recovers \val{cite landesberg recovery best-of-4}{21.0}\% of the achievable gain \cite{landesberg2026bon}; Landesberg's recovery is the quantity we call $\eta$. Multi-agent verification, also in text, separates candidates that one binary verdict would tie by adding verifiers \cite{lifshitz2025mav}; we read the probability of one call. Closest to our comparison, Bucciarelli et al.\ select among SANA-Sprint images under the GenEval detector and report that picking the image with the highest token probability beats a random pick among the images the verifier calls ``Yes'', by \val{cite vhs gains}{5.8, 3.5 and 2.5} GenEval points for three verifiers \cite{bucciarelli2026vhs}. Their gains agree in direction with ours but are not directly comparable: their verifiers are fine-tuned on detector labels, and they use one compute budget, a different generator and the category-averaged GenEval score. The read-out idea, its direction for image selection, the estimator \cite[App.~I]{nakano2021webgpt} and the gold are therefore not ours. We did not find a study that measures, for off-the-shelf MLLM judges not fine-tuned on detector labels, how much of the detector-measured best-of-$N$ gain the probability and parsed read-outs of the same judge and question recover as a function of $N$; what we add is this measurement of the size of the gain, of its source and of its cost relative to alternatives that need more judge calls.

\subsection{Holistic vs Decomposed Questions}
TIFA and DSG split a prompt into atomic questions answered by a visual question answering model \cite{hu2023tifa,cho2024dsg}. Evidence on decomposed versus holistic scoring is mixed: in GenAI-Bench a holistic probability score (VQAScore) selected images humans rated higher than decomposed questions did \cite{li2024genaibench}, while GenEval 2 found per-atom probabilities slightly better aligned with human labels than VQAScore \cite{kamath2025geneval2}. The read-out matters inside decomposed metrics too: Gecko replaces binary answer matching by answer likelihoods, which raises agreement with human ratings \cite{wiles2025gecko}. DEPICT scores identical questions with the same model and finds soft scoring better than hard answers on most of its alignment benchmarks, but does not measure best-of-$N$ selection \cite{ramos2026depict}. Our format comparison holds the judge and the read-out fixed and takes the atomic questions from GenEval's element list, the same checks the gold makes, so that only the question format varies.

\subsection{Gold for Evaluating Judges, and Combining Judges}
GenEval checks objects, counts, colours and positions with an object detector \cite{ghosh2023geneval}. GenEval 2 reports that the GenEval score falls below human scores for recent generators and answers its own atomic questions with a VLM \cite{kamath2025geneval2}; for that second reason it cannot serve as our gold. MLLM judges of text-to-image outputs have documented biases \cite{chen2024mjbench,hwang2025fooling}. In text, a panel of three smaller judges from disjoint families agrees better with humans than one large judge \cite{verga2024juries}, but it ranks models rather than selecting among images of one prompt, so the result may not carry over. Finally, searching with one verifier can degrade the score of another \cite{ma2025inferencescaling}; this is why our gold never takes part in selection.

\section{Study Design}\label{sec:setup}
\begin{figure*}[!t]
\centering
\includegraphics[width=\textwidth]{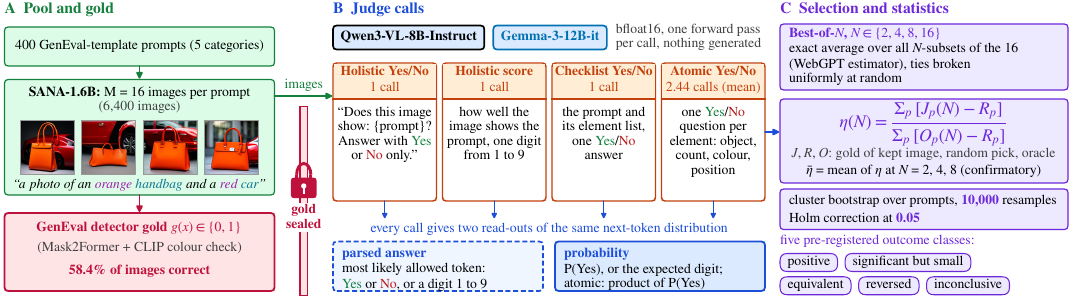}
\caption{Study design. (A) Pool and gold. The padlock marks what was fixed before any judge ran on the main pool: pool, gold and headroom gate. The gold never enters selection. (B) Every judge call yields both read-outs. (C) Exact best-of-$N$ over all $N$-subsets of the pool, summarised by $\eta(N)$ and tested with the pre-registered bootstrap tests.}
\label{fig:pipeline}
\end{figure*}
One judge call yields two read-outs of the same next-token distribution: the parsed answer and the probability of ``Yes''. Selectors built on these read-outs and several question formats pick from a fixed image pool, and each pick is scored by a detector gold fixed before any judge ran (Fig.~\ref{fig:pipeline}); tests and decision rules were pre-registered.

\subsection{Pool and Detector Gold}
All selectors pick from the same images and are scored by the same gold. We use 400 prompts written with the GenEval templates \cite{ghosh2023geneval}, covering five of its six categories (all but single object): attribute binding (\val{color_attr prompts}{82} prompts), colors (\val{colors prompts}{80}), counting (\val{counting prompts}{73}), position (\val{position prompts}{83}) and two objects (\val{two_object prompts}{82}). For each prompt $p$, SANA-1.6B \cite{xie2025sana} generates $M=16$ images $x_{p,1},\dots,x_{p,M}$ (512 pixels, 20 steps, guidance 4.5).

The gold $g(x)\in\{0,1\}$ is the verdict of the official GenEval detector pipeline on image $x$ and its prompt. Our installation scores \val{parity ours}{0.413} on Stable Diffusion v1.5 with the official prompts, against \val{parity official (GenEval paper, cite pending)}{0.43} in the GenEval paper \cite{ghosh2023geneval}, and our faster colour step reproduces the original verdict on \val{gold regression agree}{318} of 320 probe images. The gold was computed before any judge ran, and no judge or selector sees it. Of the 400 prompts, \val{prompts all wrong}{49} have no correct image and \val{prompts all correct}{98} only correct images; no selector can change their gold.

\subsection{Best-of-$N$ Selection and Selection Efficiency}
We measure a selector by the share of the gap between a random pick and an oracle pick that it recovers: 0 for a random pick, 1 for the oracle. Best-of-$N$ draws $N$ of the $M$ pool images without replacement and keeps the one the selector scores highest, breaking ties uniformly at random. The expected gold $J_p(N)$ of the kept image is computed exactly over all $N$-subsets with the estimator of the WebGPT appendix \cite[App.~I]{nakano2021webgpt}; averaging over tied images is our extension. With $k_p$ correct images in the pool, a random pick has expected gold $R_p=k_p/M$, and an oracle, which keeps a correct image whenever the subset holds one, reaches
\begin{equation}
O_p(N)=1-\binom{M-k_p}{N}\Big/\binom{M}{N}.
\end{equation}
We call $O_p(N)-R_p$ the \emph{headroom} of prompt $p$. The selection efficiency pools gains and headroom over the prompt set $P$:
\begin{equation}
\eta(N)=\frac{\sum_{p\in P}\left[J_p(N)-R_p\right]}{\sum_{p\in P}\left[O_p(N)-R_p\right]}.
\end{equation}
The confirmatory summary is $\etabar$, the mean of $\eta(2)$, $\eta(4)$ and $\eta(8)$, fixed in the pre-registration as small sampling budgets; $N=16$, the whole pool, is descriptive. Because a share can make a small gain look large, we also report the selected-image accuracy $\mathrm{Acc}@4$, the mean of $J_p(4)$ over prompts (not the GenEval overall score, which averages categories). A random pick reaches \val{random pick accuracy R}{0.584}; the oracle reaches \val{oracle O(4)}{0.781} at $N=4$ and \val{oracle O(8)}{0.837} at $N=8$.

\subsection{Judges and Read-Outs}
\label{sec:readouts}
The judges are Qwen3-VL-8B-Instruct \cite{bai2025qwen3vl} and Gemma-3-12B-it \cite{gemmateam2025gemma3} at pinned revisions; a call is one forward pass on one image and one question, with nothing generated. The probability read-out of a Yes/No question is
\begin{equation}
P(\text{Yes})=\frac{\sum_{t\in\mathcal{Y}}\pi(t)}{\sum_{t\in\mathcal{Y}}\pi(t)+\sum_{t\in\mathcal{N}}\pi(t)},
\end{equation}
where $\pi$ is the next-token distribution, $\mathcal{Y}=\{\text{Yes},\text{yes},\text{YES}\}$ and $\mathcal{N}$ holds the matching ``No'' tokens; for the 1 to 9 score it is the expected digit under $\pi$ renormalised over the nine digits. The parsed read-out is the allowed token with the highest probability (one of the six Yes/No tokens, or a digit), with exact ties going to ``Yes'' and to the highest digit.

By construction, the parsed Yes/No answer is a threshold of the same distribution as $P(\text{Yes})$: it can differ from $P(\text{Yes})>0.5$ only because it compares single tokens while $P(\text{Yes})$ sums the variants. The read-out comparison therefore measures how well $P(\text{Yes})$ orders images that receive the same parsed answer (Section~\ref{sec:source}).

\subsection{Question Formats and Their Cost}
Formats change the question, not the judge or the image; a selector costs one judge call per question and judge. The holistic Yes/No question is ``Does this image show: \{prompt\}? Answer with Yes or No only.''; the holistic score question asks for a rating from 1 to 9; the checklist question lists the prompt and its elements in one Yes/No question; the atomic format asks one Yes/No question per element. The element lists are GenEval's own decomposition of each prompt, the elements the detector verifies; they restate the prompt and add no information. In Table~\ref{tab:selectors}, each single-format comparison changes only the read-out or only the question; the three combined selectors test whether a second call adds to one. The atomic read-out multiplies the element probabilities $P(\text{Yes})$. Parsed + score tie-break orders images by the parsed answer, then by the parsed digit; the two-judge average and two phrasings order them by the mean of their two within-prompt ranks of $P(\text{Yes})$.

\begin{table}[!tb]
\renewcommand{\arraystretch}{1.08}
\caption{The nine selectors differ in question, read-out and judge calls per image; the last three combine two calls. $\prod$: product over elements. $^\ast$Qwen3-VL-8B only.}
\label{tab:selectors}
\centering
\scriptsize
\setlength{\tabcolsep}{2pt}
\begin{tabular}{@{}lllr@{}}
\toprule
Selector & Question & Read-out & Calls \\
\midrule
Yes/No parsed & holistic Yes/No & parsed & 1 \\
Yes/No $P(\text{Yes})$ & holistic Yes/No & $P(\text{Yes})$ & 1 \\
score parsed & holistic score & parsed digit & 1 \\
score expected & holistic score & expected digit & 1 \\
checklist $P(\text{Yes})$ & checklist & $P(\text{Yes})$ & 1 \\
atomic $P(\text{Yes})$ & one per element & $\prod P(\text{Yes})$ & \val{x C4 atomic calls per image}{2.44} \\
\midrule
parsed + score tie-break & Yes/No, score & parsed, then digit & 2 \\
two-judge average & Yes/No, two judges & mean rank & 2 \\
two phrasings$^\ast$ & Yes/No, two phrasings & mean rank & 2 \\
\bottomrule
\end{tabular}
\end{table}

\subsection{Pre-Registered Tests}
\label{sec:prereg}
Two confirmatory tests decide the claims. The protocol was pre-registered before the main pool was generated, and deviations are recorded as amendments; settings such as the sample size came from a 20-prompt probe whose judge scores were not joined to its gold before the protocol was fixed. The confirmatory tests are H1a, Yes/No $P(\text{Yes})$ against Yes/No parsed, and H2, atomic $P(\text{Yes})$ against Yes/No $P(\text{Yes})$, each run for both judges, with Holm correction \cite{holm1979} over these four judge-test pairs at level 0.05. The secondary comparisons have their own Holm correction and never change the confirmatory outcome: score expected against score parsed, Yes/No $P(\text{Yes})$ against parsed + score tie-break, checklist against holistic, atomic against checklist, the two-judge average against each judge, and two phrasings against one.

Two-sided percentile intervals and one-sided $p$-values come from a cluster bootstrap over prompts with 10,000 resamples shared by all selectors. Each test receives one outcome class from the difference $d$ in $\etabar$: \emph{positive} ($p_{\mathrm{Holm}}<0.05$ and $d\ge0.05$), \emph{significant but small} ($p_{\mathrm{Holm}}<0.05$, $d<0.05$), \emph{equivalent} (90\% interval inside $\pm0.05$, not multiplicity-adjusted), \emph{reversed} (95\% interval below 0) or \emph{inconclusive}.

Before any judge ran, a gate on the gold alone checked that the pool could reveal a difference: mean $O_p(8)-R_p$ of at least 0.20, at least 180 informative prompts (some but not all images correct), and a simulated minimum detectable difference in $\etabar$ of at most 0.10. The pool gave \val{gate mean O(8)-R}{0.253}, \val{gate informative prompts}{253} and \val{gate MDE}{0.088}.

\section{Results}
\begin{figure}[!t]
\centering
\includegraphics[width=\columnwidth]{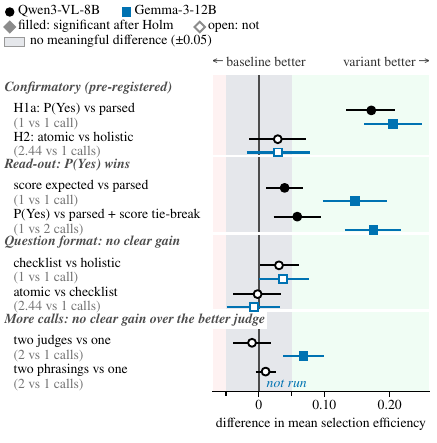}
\caption{Reading $P(\text{Yes})$ wins every read-out comparison; changing the question or adding calls brings no clear gain over the better judge. Each row is a paired test, variant minus baseline in mean selection efficiency $\etabar$, with unadjusted 95\% prompt-bootstrap intervals; grey zone: inside the pre-registered margin of $\pm0.05$; red or green zone: the baseline or the variant ahead by more. Filled markers: significant after Holm correction (confirmatory tests over four, exact values in Table~\ref{tab:confirmatory}; secondary comparisons over their own eleven).}
\label{fig:tests}
\end{figure}

$\etabar$ is 0 for a random pick and 1 for the oracle, paired plots and tables show a variant minus its baseline, and analyses that were not pre-registered are marked exploratory. The paired tests give the paper's answer in one view: every read-out comparison is significant in favour of the probability read-out, no question-format comparison is, and the only significant gain from a second call is the two-judge average over the weaker judge (filled markers in Fig.~\ref{fig:tests}).

\begin{table*}[!t]
\renewcommand{\arraystretch}{1.15}
\caption{Main result: reading $P(\text{Yes})$ instead of the parsed answer helps both judges at no extra call (H1a), while one question per element instead of one holistic question adds no confirmed gain (H2). $^\dagger$Inflated by Gemma-3-12B's saturated parsed answers (Table~\ref{tab:ties}).}
\label{tab:confirmatory}
\centering
\footnotesize
\setlength{\tabcolsep}{5pt}
\setlength{\tabcolsep}{2.6pt}
\begin{tabular}{@{}lclccccccl@{}}
\toprule
 & & & \multicolumn{3}{c}{mean selection efficiency $\bar\eta$} & \multicolumn{3}{c}{accuracy at $N=4$ (\%)} & \\
\cmidrule(lr){4-6}\cmidrule(lr){7-9}
Test & Calls & Judge & baseline & variant & difference [95\% CI] & baseline & variant & difference & outcome \\
\midrule
\textbf{H1a}: read-out & 1 vs 1 & Qwen3-VL-8B & 0.415 & 0.587 & \textbf{+0.172} [0.134, 0.209] & 66.6 & 69.8 & +3.2 & \outpos{positive} \\
parsed vs \kwread{$P(\text{Yes})$} &  & Gemma-3-12B & 0.303 & 0.508 & \textbf{+0.205} [0.161, 0.249] & 64.3 & 68.2 & +4.0 & \outpos{positive}$^\dagger$ \\
\midrule
\textbf{H2}: question format & 1 vs 2.44 & Qwen3-VL-8B & 0.587 & 0.616 & +0.029 [$-$0.014, 0.073] & 69.8 & 70.5 & +0.7 & \outinc{inconclusive} \\
holistic vs \kwfmt{atomic} &  & Gemma-3-12B & 0.508 & 0.538 & +0.030 [$-$0.018, 0.078] & 68.2 & 68.8 & +0.6 & \outinc{inconclusive} \\
\bottomrule
\end{tabular}

\end{table*}

\subsection{How Large Is the Gain?}
\label{sec:size}
Table~\ref{tab:confirmatory} lists each confirmatory test with its baseline first, the parsed answer for H1a and the holistic question for H2, and gives its pre-registered outcome class after Holm correction over the four tests (Section~\ref{sec:prereg}). Reading $P(\text{Yes})$ instead of the parsed answer (H1a) is \emph{positive} for both judge families ($p_{\mathrm{Holm}}\le\val{H1a Qwen p_holm}{0.0004}$), and on the detector's scale the gain is modest: \val{H1a Qwen dJ4 points abs}{3.2} points of $\mathrm{Acc}@4$ for Qwen3-VL-8B and \val{H1a Gemma dJ4 points abs}{4.0} for Gemma-3-12B, on a scale from \val{random pick accuracy R, percent}{58.4}\% for a random pick to \val{oracle O(4), percent}{78.1}\% for the oracle. It is free, since both read-outs come from the same call.\ifhumancheck{} For Qwen3-VL-8B, the human rater agrees with its direction but not with its detector-measured size (Section~\ref{sec:gold}).\else{} It was not checked against human ratings.\fi{} The larger Gemma-3-12B value comes from its weaker parsed baseline (Section~\ref{sec:source}).

\begin{figure}[!t]
\centering
\includegraphics[width=\columnwidth]{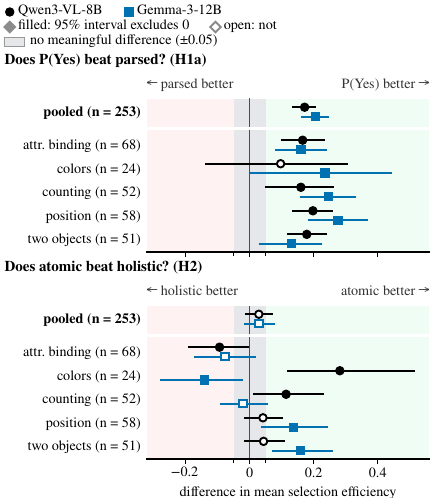}
\caption{$P(\text{Yes})$ beats the parsed answer in every category for both judges (top); atomic questions help in some categories and hurt in others (bottom). Difference in $\etabar$ per GenEval category with 95\% prompt-bootstrap intervals, exploratory and not adjusted for the ten comparisons per panel; filled markers: interval excludes zero; grey zone: inside $\pm0.05$. Pooled: the confirmatory H1a and H2. $n$: prompts with some but not all images correct.}
\label{fig:category}
\end{figure}

The gain is not carried by one category: the probability read-out is ahead of the parsed answer in every GenEval category for both judges, and the one interval that includes zero, \emph{colors} with Qwen3-VL-8B, belongs to the category with the fewest informative prompts (Fig.~\ref{fig:category}, top; exploratory, unadjusted).

H2 is inconclusive for both judges ($p_{\mathrm{Holm}}=\val{H2 Qwen p_holm 2dp}{0.19}$ each): atomic $P(\text{Yes})$ is slightly ahead of Yes/No $P(\text{Yes})$, but its intervals include zero (Table~\ref{tab:confirmatory}; open markers in Fig.~\ref{fig:tests}). Nor is this evidence of equivalence: the 90\% intervals reach \val{H2 Qwen ci90 high}{0.065} and \val{H2 Gemma ci90 high}{0.071}, beyond the margin of 0.05.

\subsection{How Does It Change with $N$?}
\begin{figure}[!t]
\centering
\includegraphics[width=\columnwidth]{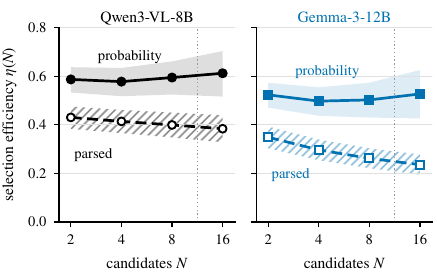}
\caption{The probability read-out keeps a roughly constant share of the headroom as $N$ grows; the parsed answer loses share. Selection efficiency $\eta(N)$ of Yes/No $P(\text{Yes})$ (solid) and Yes/No parsed (dashed); the headroom $O(N)-R$ grows from \val{headroom O(2)-R}{0.114} at $N=2$ to \val{headroom O(16)-R}{0.294} at $N=16$. Bands: exploratory 95\% prompt-bootstrap intervals; $N=16$ (right of the dotted line) is descriptive.}
\label{fig:eta}
\end{figure}

The two read-outs drift apart as $N$ grows: Yes/No $P(\text{Yes})$ keeps a roughly constant share of the headroom, while Yes/No parsed loses share (Fig.~\ref{fig:eta}), most for Gemma-3-12B (\val{eta(2) gemma3_12b/yn_parsed}{0.349} at $N=2$, \val{eta(8) gemma3_12b/yn_parsed}{0.262} at $N=8$). Not every probability read-out is flat: Gemma-3-12B's score expected falls from \val{eta(2) gemma3_12b/score_logit}{0.441} to \val{eta(8) gemma3_12b/score_logit}{0.352} over the same range. These patterns are descriptive; we test no trend in $N$. No selector comes close to the oracle ($\eta=1$). The best $\etabar$, from checklist $P(\text{Yes})$, is \val{eta_bar qwen3vl_8b/checklist_logit}{0.618} for Qwen3-VL-8B and \val{eta_bar gemma3_12b/checklist_logit}{0.546} for Gemma-3-12B.

\begin{table}[!tb]
\renewcommand{\arraystretch}{1.08}
\caption{The Yes/No parsed answer leaves a tied top score for almost every prompt, $P(\text{Yes})$ almost never; Gemma-3-12B says ``Yes'' far more often than the detector accepts an image (\val{random pick accuracy R, percent}{58.4}\% of images).}
\label{tab:ties}
\centering
\scriptsize
\setlength{\tabcolsep}{3pt}
\begin{tabular}{@{}lcc@{}}
\toprule
 & Qwen3-VL-8B & Gemma-3-12B \\
\midrule
\multicolumn{3}{@{}l}{\emph{Prompts (of 400) with a tied top score}} \\
\quad Yes/No parsed & 386 & 389 \\
\quad parsed + score tie-break & 310 & 383 \\
\quad Yes/No $P(\text{Yes})$ & 10 & 9 \\
\midrule
\multicolumn{3}{@{}l}{\emph{Parsed \yesw{Yes}/\now{No} answers on the 6,400 images}} \\
\quad share of \yesw{Yes} answers & 63.2\% & \textbf{74.5\%} \\
\quad prompts with 16 of 16 \yesw{Yes} & 106 & \textbf{131} \\
\bottomrule
\end{tabular}

\end{table}

\subsection{Where Does It Come From?}
\label{sec:source}
By construction, the H1a gain comes from ordering images that share a parsed answer. The parsed answer is a threshold of the same distribution as $P(\text{Yes})$ (Section~\ref{sec:readouts}). In an exploratory check, it equals $P(\text{Yes})>0.5$ on all \val{x C1 qwen3vl_8b agree}{6,400} images of each judge. The parsed answer leaves a tied top, two or more of the 16 images of a prompt sharing the highest score, for almost every prompt, and $P(\text{Yes})$ almost never does (Table~\ref{tab:ties}). The pre-registered tie decomposition therefore adds nothing beyond this construction.

What matters is how well $P(\text{Yes})$ orders images inside an answer group. In an exploratory analysis, we measure this with a \emph{within-answer AUC}: over all pairs of one detector-correct and one incorrect image of the same prompt with the same parsed answer, the probability that $P(\text{Yes})$ ranks the correct image higher, with ties counted as one half (0.5 is chance). Pairs are pooled over prompts, with 95\% prompt-bootstrap intervals. Inside the parsed-Yes group, the AUC is \val{x C2 qwen3vl_8b auc yes}{0.640} [\val{x C2 qwen3vl_8b auc yes ci low}{0.602}, \val{x C2 qwen3vl_8b auc yes ci high}{0.677}] over \val{x C2 qwen3vl_8b pairs yes}{3,853} pairs for Qwen3-VL-8B and \val{x C2 gemma3_12b auc yes}{0.643} [\val{x C2 gemma3_12b auc yes ci low}{0.611}, \val{x C2 gemma3_12b auc yes ci high}{0.674}] over \val{x C2 gemma3_12b pairs yes}{5,580} pairs for Gemma-3-12B.

The Yes group matters most for which image is kept. Whenever a candidate is parsed ``Yes'', both read-outs keep an image from the Yes group. At $N=2$, a pair with one ``Yes'' and one ``No'' therefore adds no gain, and pairs of two ``Yes'' images carry \val{x C2 qwen3vl_8b N2 share yes}{0.63} [\val{x C2 qwen3vl_8b N2 share yes ci low}{0.52}, \val{x C2 qwen3vl_8b N2 share yes ci high}{0.73}] of the gain for Qwen3-VL-8B and \val{x C2 gemma3_12b N2 share yes}{0.84} [\val{x C2 gemma3_12b N2 share yes ci low}{0.77}, \val{x C2 gemma3_12b N2 share yes ci high}{0.89}] for Gemma-3-12B (exploratory). Inside the parsed-No group, the AUC is higher, \val{x C2 qwen3vl_8b auc no}{0.731} [\val{x C2 qwen3vl_8b auc no ci low}{0.682}, \val{x C2 qwen3vl_8b auc no ci high}{0.777}] and \val{x C2 gemma3_12b auc no}{0.740} [\val{x C2 gemma3_12b auc no ci low}{0.682}, \val{x C2 gemma3_12b auc no ci high}{0.798}], but this group decides the pick only when no candidate is parsed ``Yes''.

The larger H1a of Gemma-3-12B does not come from better probabilities. Within the Yes group, the two judges rank about equally well. Gemma-3-12B answers ``Yes'' far more often than the detector accepts an image (Table~\ref{tab:ties}), so its Yes group is larger and more mixed. Its parsed baseline is weaker, and its probability read-out is not stronger (Table~\ref{tab:confirmatory}).

A second parsed question does not break the ties as well as $P(\text{Yes})$ does. Yes/No $P(\text{Yes})$ beats parsed + score tie-break for both judges, a positive outcome in the secondary family (Fig.~\ref{fig:tests}). The tie-break leaves many tops tied, most for Gemma-3-12B (Table~\ref{tab:ties}), whose unconstrained greedy answer to the score question is 9 for \val{gemma3_12b greedy 9 share, percent}{80.9}\% of the images (\val{qwen3vl_8b greedy 9 share, percent}{17.8}\% for Qwen3-VL-8B).

\subsection{Do Costlier Question Formats Help?}
No question format brings a confirmed gain over Yes/No $P(\text{Yes})$ (open markers in Fig.~\ref{fig:tests}), whether it costs one call or \val{x C4 atomic calls per image}{2.44} (Fig.~\ref{fig:hero}(c), Qwen3-VL-8B). At the same cost of one call, checklist against holistic is inconclusive for both judges.

The inconclusive pooled H2 hides category effects of opposite sign: intervals exclude zero on both sides, and for \emph{colors} the sign flips between the judges (Fig.~\ref{fig:category}, bottom; exploratory, unadjusted). Attribute binding is the only category where both point estimates are negative, and its Qwen3-VL-8B interval excludes zero only barely and not under within-category resampling. This is heterogeneity worth testing, not a finding.

\subsection{Does a Second Judge Help?}
The two-judge average (2 calls) does not beat the better judge (Fig.~\ref{fig:tests}, last rows): against Qwen3-VL-8B alone it differs by $\val{H3 ens_rank vs Qwen diff}{-0.010}$ (equivalent within the margin), and against Gemma-3-12B alone it gains \val{H3 ens_rank vs Gemma diff abs}{0.068}. Two phrasings of the Qwen3-VL-8B question (2 calls) are equivalent to one phrasing ($\val{H3 ens_qwen2 vs Qwen diff}{+0.010}$).

\subsection{Robustness}
Neither judge produced an answer that failed to parse. In an exploratory check, resolving exact token ties the other way (``No'' and the lowest digit) changes H1a from \val{x C5 H1a qwen3vl_8b stored rule}{0.172} to \val{x C5 H1a qwen3vl_8b opposite rule}{0.165} for Qwen3-VL-8B and from \val{x C5 H1a gemma3_12b stored rule}{0.205} to \val{x C5 H1a gemma3_12b opposite rule}{0.202} for Gemma-3-12B; the score and tie-break comparisons move by about \val{x C5 max shift H1b H1c}{0.002}. A second bootstrap seed (\val{x C5 second seed}{777}), also exploratory, leaves all four confirmatory outcome classes unchanged. Full $\eta(N)$ tables for all \val{selectors in summary.csv}{32} selectors, including the unconstrained greedy-token variants, and the tie decomposition for every parsed selector are available on request.

\ifhumancheck
\begin{table*}[!t]
\renewcommand{\arraystretch}{1.1}
\caption{The detector is stricter than the human rater, and the two agree least on the pivotal images, on which the two Qwen3-VL-8B read-outs keep images with opposite detector verdicts. Agreement and $\kappa$ are weighted estimates; the last two columns are raw counts. $^\ast$: a pre-registered concern flag fired.}
\label{tab:s02}
\centering
\footnotesize
\setlength{\tabcolsep}{5pt}
\begin{tabular}{@{}lccc>{\centering}p{2.0cm}>{\centering\arraybackslash}p{2.0cm}@{}}
\toprule
Images & Sampled & Agreement with the \ratw{rater} [95\% CI] & Cohen's $\kappa$ & \detw{Detector} rejects, \ratw{rater} accepts & \detw{Detector} accepts, \ratw{rater} rejects \\
\midrule
all sampled images (pool)$^\ast$ & 200 & 0.806 [0.741, 0.864] & 0.588 & 57 & 6 \\
pivotal images$^\ast$ & 100 & \textbf{0.600} [0.487, 0.698] & 0.289 & 38 & 3 \\
other images & 100 & 0.839 [0.764, 0.905] & 0.650 & 19 & 3 \\
\bottomrule
\end{tabular}

\end{table*}
\fi

\ifhumancheck
\section{Does a Human Confirm the Gain?}
\label{sec:gold}
\subsection{Why and Design}
The detector matters most where the two read-outs part ways. We check it closely on the \emph{pivotal pairs}: the image of a prompt with the highest Qwen3-VL-8B $P(\text{Yes})$ and another that the parsed answer ties with it, with opposite detector verdicts. A detector error on them changes the measured size even if it is accurate elsewhere; a pre-registered check compares it with one human rater. In short, the detector is stricter than the rater, most of all on these images; the rater agrees with the direction of the Qwen3-VL-8B gain, not with its detector-measured size.

We sample one pair from each of ten prompts per category (\val{S02 pivotal n}{100} pivotal images) and \val{S02 rest n}{100} other images, half detector-correct. One rater, an author, judged the \val{S02 pool n}{200} images and \val{S02 repeats}{20} repeats one at a time in random order (one question per GenEval check, then an overall verdict), under instructions fixed before rating that accept partly hidden or poorly drawn objects. No detector verdict, judge score, selector or pair was shown, so pairs were never compared. In about \val{S02 active rating minutes, rounded}{26} active minutes, the rater repeated \val{S02 repeats same}{19} of \val{S02 repeats}{20} verdicts, and no overall verdict contradicted its element answers; inter-rater agreement was not measured.

\subsection{Agreement}
Table~\ref{tab:s02} gives the agreement between detector and rater and Cohen's $\kappa$, with H\'ajek (inverse-probability) weights so that each row describes a population, not the sample: the 6,400-image pool (first row), all pivotal images, or all other images; intervals are 95\% stratified bootstrap. Its last two columns count disagreements among the sampled images without weights, so they do not reproduce the weighted agreement. Nearly all disagreements are images the detector rejects and the rater accepts, in every category, mostly missed objects (\val{S02 elements object det0_hum1}{25} element checks) and colours (\val{S02 elements color det0_hum1}{21}). With one rater, detector strictness and rater leniency cannot be separated. Detector and rater disagree most on the pivotal images, where the two read-outs part ways, partly by construction, since images that the parsed answer ties and the detector splits are often borderline.

\subsection{Pivotal Pairs (Exploratory)}
The detector favours the probability pick in \val{S02 pairs detector favours logit}{43} of the \val{S02 pairs}{50} pairs and the parsed alternative in \val{S02 pairs detector favours parsed}{7}; the rater's verdicts favour them in \val{S02 pairs human logit better}{10} and \val{S02 pairs human parsed better}{1}, respectively, and give both images the same verdict in the other \val{S02 pairs human ties}{39}, nearly all correct. The rater thus agrees with the direction on these pairs, but most of the detector-measured difference comes from images that the detector rejects and the rater accepts, a result against the authors' interest. We cannot exclude that $P(\text{Yes})$ and the detector share a preference for clearly visible objects. The counts are not a size: the check samples only Qwen3-VL-8B pairs, defined on all 16 images, without weights, and a more lenient gold would also move the random and oracle terms of $\eta$. They say nothing about Gemma-3-12B, H2 or the secondary tests.

\subsection{Pre-Registered Concerns}
Four of five pre-registered flags fired (Table~\ref{tab:s02}): agreement below \val{cite geneval agreement}{0.83} on the pool, GenEval's human agreement on older generators \cite{ghosh2023geneval}; below 0.80 on the pivotal images; below 0.75 on attribute binding (\val{S02 tag:color_attr agreement}{0.653}, the lowest category); and \val{S02 pairs not in detector order, percent}{80}\% of the pivotal pairs not in the detector's order (threshold 20\%); as pre-registered, none changes an outcome class.
\fi
\section{Conclusion}
For open MLLM judges whose token probabilities are accessible, selecting among GenEval-style text-to-image samples by the probability of ``Yes'' rather than the parsed answer is a free improvement of modest size under the detector gold. It comes from ordering images with the same parsed answer, and options that cost two or more judge calls per image add no confirmed gain over the better judge's one-call read-out. \ifhumancheck One human rater agrees with the direction for Qwen3-VL-8B but gives both images of most pivotal pairs the same verdict, so the size under human labels stays open, as do other generators, prompt sets and judges.\else The size under human labels stays open, as do other generators, prompt sets and judges.\fi{} We tested one generator, one benchmark family and two open judges, with element lists taken from the gold's decomposition; repeated sampling, pairwise judging and reward models as selectors remain untested. The best mean selection efficiency over $N=2,4,8$ is \val{eta_bar qwen3vl_8b/checklist_logit}{0.618}: a better read-out closes only part of the gap to the oracle.

\section*{Acknowledgment}
The authors would like to thank the Faculty of Information Technology at the University of Science, Vietnam National University, Ho Chi Minh City (VNU-HCM) for providing the academic environment and computational resources that supported this research.

\bibliographystyle{IEEEtran}
\bibliography{refs}

\end{document}